\documentclass{llncs}

\usepackage[T1]{fontenc}

\usepackage{graphicx}

\usepackage{hyperref}
\usepackage{color}

\usepackage{xcolor}
\usepackage{listings}

\lstdefinelanguage{Turtle}{
  morekeywords={a,@prefix,@base},
  morecomment=[l]{\#},
  morestring=[b]"
}

\usepackage{float}

\usepackage{marvosym}

\begin{document}

\title{KG-Based Memory of Intervention Scenarios and Decisions for Agents Assisting Industrial Maintenance}

\titlerunning{KG-Based Memory for Industrial Maintenance}

\author{Krysto Dagues de La Hellerie\textsuperscript{\Letter}\inst{1,2}\orcidID{0009-0002-3353-8213} \and Mokhtar Boumedyen Billami\inst{2}\orcidID{0000-0003-4428-4298} \and Catherine Faron\inst{1}\orcidID{0000-0001-5959-5561} \and Fabien Gandon\inst{1}\orcidID{0000-0003-0543-1232} \and Pierre Monnin\inst{1}\orcidID{000-0002-2017-8426}}

\authorrunning{K. Dagues de La Hellerie et al.}

\institute{Université Côte d'Azur, Inria, CNRS, I3S, Sophia-Antipolis, France \\ 
\texttt{\{catherine.faron, fabien.gandon, pierre.monnin\}@inria.fr} \and
Berger-Levrault, France \\
\texttt{\{k.daguesdelahellerie, mb.billami\}@berger-levrault.com}}

\maketitle              

\begin{abstract}

The operational memory of maintenance technicians constitutes a strategic asset that is rarely formalized.  In industrial environments, this knowledge, accumulated through years of field experience, is primarily transmitted orally and remains highly vulnerable to staff turnover. This thesis aims to create a structured memory of the heterogeneous data associated with industrial maintenance interventions, \textit{e.g.}, involving causal, temporal, and procedural information.
In particular, we want to design and evaluate methods based on LLM agents that manage and access an integrated memory of maintenance interventions in the form of a knowledge graph.  
To achieve this, we address several research challenges: 
assess the memory forms supported by current memory systems w.r.t. requirements of industrial maintenance; design a memory model adapted to industrial entities and sequences; automatically extract, update and use this memory in the agents; and evaluate the methods in a real-world context. 
In our preliminary work, we have surveyed the various forms of memory in order to compare features of existing memory systems with the requirements of industrial maintenance, which combines abstract concepts with concrete interventions. This led us to propose a taxonomy of memory forms unifying definitions from the fields of cognitive science, knowledge management, and artificial intelligence.

\end{abstract}

\section{Introduction and Problem Statement}

The rise of AI agents based on Large Language Models (LLM)\footnote{In this paper, the term ``agent'' refers to an LLM-driven agent system~\cite{DBLP:journals/corr/abs-2504-15965}.} has induced a proliferation of memory frameworks that are designed to extend their capabilities beyond the limits of a single context window. Systems such as Mem0~\cite{DBLP:conf/ecai/ChhikaraKASY25}, Zep~\cite{DBLP:journals/corr/abs-2501-13956}, MemOS~\cite{DBLP:journals/corr/abs-2507-03724}, or MemGPT~\cite{DBLP:journals/corr/abs-2310-08560} aim to give agents persistent and retrievable memory using varied architectures such as vector stores, temporal knowledge graphs, or paging systems inspired from operating systems. This reflects a growing consensus that memory is a primary concern in the design of AI systems.

Despite this diversity of approaches, these frameworks share a common orientation: they are built for generality, and optimized for conversational settings. Their evaluation benchmarks are usually adapted for dialogue scenarios, and their systems are typically oriented on facts extracted from conversations, or user preferences. This design philosophy, while broadly applicable, leaves aside the use case of industrial maintenance. 

The knowledge that matters in a Computerized Maintenance Management System (CMMS) is not only conversational: it also lives in intervention reports, incident records, technical procedures, and causal chains between equipment states and corrective actions. Additionally, many CMMS processes still rely heavily on human experience and oral transmission, such as incident analysis, diagnostic capitalization, intervention planning, and decision documentation. This makes it essential to structure this knowledge into a computerized memory accessible by both humans and AI agents to ensure its durability and actionability.
However, as illustrated before, knowledge in CMMS is procedural, temporal, and domain-specific. Maintenance operations thus involve various forms of memory at different levels of abstraction, such as procedural memory (e.g., general repair and maintenance procedures), episodic memory (e.g., specific intervention reports), and semantic memory (e.g., machine documentation),
making current generic memory frameworks inadequate for our purpose because they do not address each of the memory types involved~\cite{DBLP:conf/ecai/ChhikaraKASY25,DBLP:conf/nips/GutierrezS0Y024,DBLP:journals/corr/abs-2501-13956}. However, the different forms of memory remain to be properly established, given the conceptual misalignments in the literature and recent frameworks, which raises the concern of defining memory itself.
Some works define memory as a simple storage system, and others define it as a complex mechanism~\cite{walsh1991organizational,bannon1996shifting,DBLP:journals/corr/abs-2504-15965,DBLP:journals/corr/abs-2512-13564}. 
The conceptual confusion has even increased with the 2024-2026 wave of new LLM agentic memory frameworks (See Section~\ref{RWork1}).

This thesis aims to propose a memory architecture specifically designed for the representation and exploitation of industrial intervention knowledge.
This architecture will consolidate the previously scattered practices and interventions of technicians into a structured, shared memory capable of bringing together historical data, textual reports, and operational procedures in a single space, thus providing a contextual, procedural, and temporal overview of past interventions. Such an approach will make it possible to transform a multitude of individual approaches into a well-equipped collective intelligence, accessible in real time and directly usable in the field.

By explicitly modeling domain constraints, entities, and relationships in a structured and queryable space,  
Knowledge Graphs~(KGs) enable a form of memory that goes beyond simple retrieval. 
They provide traceability and explainability, and can serve as a unifying layer for heterogeneous data sources. Combined with recent advances in LLM-based extraction, they open the way to a memory that is both automatically populated from textual sources and formally grounded in domain knowledge.
This motivates their central role in the following objectives of this thesis: 
\begin{itemize}
  \item Design a KG-based memory capable of representing, linking, and exploiting the experiences gained from maintenance interventions.
  \item Develop methods for automatically constructing and updating this memory from heterogeneous textual sources (reports, forms, procedures).
  \item Define and validate evaluation mechanisms to measure the quality, relevance, and impact of the memory on reasoning and decision-making in CMMS.
\end{itemize}

The remainder of this paper is organized as follows. 
Section~\ref{Importance} discusses the importance of this work. Section~\ref{RWork} reviews related work. Section~\ref{Rquestions} states the research questions, Section~\ref{PResults} presents preliminary results, and Section~\ref{Evaluation} discusses the evaluation methodology. Finally, Section~\ref{Conclusion} summarizes this paper. 

\section{Industrial and Academic Importance}\label{Importance}

This PhD thesis, which began in February 2026, jointly supervised by Inria and the company Berger-Levrault\footnote{\url{https://www.berger-levrault.com/ca/en/berger-levrault-group/}}, is motivated by the often underestimated risk of know-how loss in an industrial context. 
It is primarily intended for industrial companies whose operational continuity depends on the availability and reliability of their equipment: every unexpected breakdown, every redundant diagnosis, and every repeated error directly translates into costs. By formalizing the collective memory of technicians within a KG, this work addresses a critical need: capitalizing on field experience rather than letting it be diluted by departures, staff turnover, or simply the passage of time.
Despite the recent proliferation of memory frameworks and knowledge management systems in the artificial intelligence literature, none of them specifically target CMMS to our knowledge, leaving a significant gap between general-purpose solutions and the practical realities of industrial maintenance as previously illustrated. 
More generally, the contributions of this thesis could extend to any field where the transmission of critical expertise remains informal today, thereby contributing to a more sustainable and resilient vision of professional knowledge management.

Beyond immediate industrial challenges, this research may also be of interest to the scientific community working at the intersection of artificial intelligence, knowledge representation, and natural language processing, as it aims to develop and use methods for extracting and structuring information from heterogeneous textual sources.
Furthermore, this thesis may resonate with the Semantic Web community, as the use of KGs, ontologies, and structured representations of domain expertise aligns closely with its core objectives of making knowledge machine-readable, interoperable, and reusable across systems.

\section{Related Work}\label{RWork}

\subsection{Memory definition} \label{RWork1}

A great deal of research on defining memory has already been conducted in multiple fields.
Psychology and cognitive neurosciences studied human memory, knowledge management surveyed and designed corporate memories for decades, and artificial intelligence research developed many types of memories including the latest agentic memory architectures. 
Across these domains, several core memory categories recur, including short-term vs. long-term memory, working memory, explicit vs. implicit memory, as well as episodic and semantic memory~\cite{tulving1972episodic,squire1992declarative,stein1995organization,DBLP:journals/corr/abs-2504-15965}. However, this terminological overlap should not be mistaken for conceptual alignment. While some terms are reused across the three fields, they do not always designate the same kind of entity: in some cases they refer to cognitive functions, in others to organizationally externalized knowledge and procedures, and in others to computational mechanisms or implementation choices in AI systems~\cite{walsh1991organizational,stein1995organization,DBLP:journals/corr/abs-2512-13564,DBLP:journals/corr/abs-2504-15965}.
We observe that these domains do not use entirely different vocabularies, but that they reuse a partially shared vocabulary with shifted meanings, scopes, and assumptions. 
The confusion has become consequential with the 
recent wave of LLM agentic memory architectures, where, e.g., Mem0~\cite{DBLP:conf/ecai/ChhikaraKASY25} labels a vector store of conversations as ``long-term memory'' without providing an explicit definition of the term, Zep~\cite{DBLP:journals/corr/abs-2501-13956} distinguishes episodic/semantic memory in a temporal KG, HippoRAG~\cite{DBLP:conf/nips/GutierrezS0Y024} reinterprets ``long-term memory'' as hippocampal indexing over a KG using a framing taken directly from neuroscience, whereas MemGPT~\cite{DBLP:journals/corr/abs-2310-08560} drops the cognitive vocabulary entirely and recasts the problem as operating-system context paging. These discrepancies motivates the need for a unified conceptual framework, e.g., enabling the meaningful comparison of memory system with application requirements.

\subsection{Knowledge Graph-Based Memory}

For several years now, KGs have emerged as a central paradigm for semantic representation and the structuring of explicit knowledge. Their use has now expanded to include the modeling of explicit memories for intelligent agents and decision support systems. 
Recent work by Microsoft on GraphRAG~\cite{DBLP:journals/corr/abs-2404-16130} proposes a framework for graph-augmented indexing and generation, where the KG acts as a persistent, queryable, and explainable long-term memory. This approach combines the power of LLMs with the logical structure of KGs to improve the traceability of responses and temporal contextualization.
Among recent memory frameworks based on graphs, Zep~\cite{DBLP:journals/corr/abs-2501-13956} uses semantic and episodic memory with an architecture based on a temporal graph, while HippoRAG~\cite{DBLP:conf/nips/GutierrezS0Y024} makes the use of a hippocampal indexing mechanism on a KG as a long-term memory.

\subsection{Benchmarks and Datasets} \label{BD}

In terms of evaluation,  most current memory frameworks are evaluated using LoCoMo~\cite{DBLP:conf/acl/MaharanaLTBBF24} and LongMemEval~\cite{DBLP:conf/iclr/WuWYZCY25}. However, these benchmarks are designed for generic long conversations and do not target industrial maintenance, which makes them inadequate for our purpose. 
Their scope has also been shown to be narrow: \cite{DBLP:journals/corr/abs-2507-05257} reports that LoCoMo features relatively short conversations and that LongMemEval relies on synthetic conversations with limited topical diversity. Additionally, both cover only one of four core memory competencies, accurate retrieval, leaving test-time learning, long-range understanding and selective forgetting unaddressed~\cite{DBLP:journals/corr/abs-2507-05257}.
Some tools and datasets related to industrial maintenance do exist, such as the MaintNorm corpus~\cite{bikaun2024maintnorm} and MaintIE~\cite{DBLP:conf/coling/Bikaun0SLH24}, which introduce an annotation schema and a dataset for entity and relationship recognition in maintenance reports, or MaintNet~\cite{DBLP:conf/coling/AkhbardehDZ20}, a corpus and platform dedicated to natural language-based predictive maintenance. 
These datasets address parts of the evaluation we aim to perform but do not cover the global scope of our pipeline. Thus, they will serve as a basis for our complete evaluation.

Criteria beyond answer accuracy must be taken into account in LLM-based memory system evaluation. Token consumption and latency have recently become first-class evaluation dimensions \cite{DBLP:conf/ecai/ChhikaraKASY25,DBLP:journals/corr/abs-2501-13956,DBLP:journals/corr/abs-2507-03724,DBLP:journals/corr/abs-2604-01707}, extending to monetary cost per query and GPU usage~\cite{DBLP:journals/corr/abs-2507-05257}. \cite{DBLP:journals/corr/abs-2604-01707}~shows that high-performing frameworks such as Zep and MemOS achieve their accuracy at substantial token cost, with Zep's cost growing as dialogue history accumulates. These measurements, however, are reported under generic conversational settings. Whether the resulting trade-offs hold under the constraints of an industrial maintenance setting, where an agent must answer during an intervention based on a memory that grows continuously with each work order, has not been established yet.

\section{Motivating Use Case and Research Questions}\label{Rquestions}

\subsection{Use Case Scenario}

This thesis is motivated by the following use case, grounded in industrial maintenance practices.
A maintenance technician faces a malfunction in a specific piece of equipment. Under current practices, to resolve the issue, the technician must manually query a CMMS using two separate approaches: retrieving past work orders with comparable symptoms or equipment, and consulting the corresponding technical documentation. These two sources are stored separately and must be cross-referenced by the technician. 
This thesis aims to replace this manual and tedious process by allowing the technician to describe the problem in natural language. The system will retrieve both the relevant documentation and comparable past intervention records, and then combine them into an actionable response rather than simply returning a list of documents. 
Still, it is essential that each element of this response can be traced back to its original file or document, so that the technician can assess its reliability before acting on it. This scenario serves as the basis for the evaluation protocol associated with the research questions raised below.

\subsection{Research Questions and Hypotheses}

Based on the objective of this thesis and our review of the literature, we have identified three research questions (RQ) that represent scientific challenges and barriers to achieving our goals, and our hypotheses (H) to address them.

\paragraph{RQ1.} How to assess the memory forms supported by current memory systems and align them with requirements of industrial maintenance?

As stated in Section~\ref{RWork}, there are multiple conceptual misalignments regarding the definition of memory and its various subcategories, and no reliable reference providing an explicit characterization of the different forms of memory. 
It is thus difficult to compare different memory frameworks, let alone match their characteristics with application requirements.

\paragraph{H1.} We posit that a unified taxonomy of the different forms of memory will enable the unambiguous specification of both the capabilities of memory systems and application requirements, thereby supporting the selection of adequate systems w.r.t. their requirements. To ground this taxonomy in relevant literature, we aim to reconcile definitions from three scientific fields that have studied memory: (i) human memory as it is the inspiration of many agent-based memory systems, (ii) organizational memory as it is one of the closest precedents for the recent memory systems built for LLM-driven agent systems, and (iii) artificial intelligence, especially LLM agent-based memory systems. By covering these three fields, our taxonomy will also support the identification of currently overlooked aspects in agent-based memory, hence driving further research (See Section~\ref{PResults}).

\paragraph{RQ2.} Which design for a memory system capable of representing, linking, and retrieving the insights from maintenance interventions?

Designing a memory system capable of simultaneously capturing industrial-related entities (equipment,
actions, causes), domain constraints, procedural sequences, and temporal relationships presents several challenges. 
The heterogeneous data of industrial maintenance imply the implementation of several forms of memory, each with its own information management processes.
The model also needs to be sufficiently expressive to represent the complexity of maintenance interventions, without sacrificing clarity, scalability, or usability. 
Finding the right balance between the model’s semantic richness and its operational feasibility is a central challenge, and a major concern of evaluation (See Section~\ref{Evaluation}).

\paragraph{H2.} Knowledge graphs (KG) could provide a suitable formalism for such a memory system, as they naturally balance semantic richness and operational feasibility. By representing knowledge as typed nodes (equipment, actions, causes) connected by labeled edges, a KG can directly address the heterogeneous structure of maintenance knowledge. When used with a domain ontology, a knowledge graph can provide consistent typing, and enable reasoning with explainable results, while remaining scalable.

\paragraph{RQ3.} Which methods for automatically constructing and updating memory from heterogeneous sources?

Incident reports, which are often written in natural language, contain implicit, ambiguous, or incomplete information. 
One challenge is to correctly identify entities, causal relationships, and sequences of actions. 
Another bottleneck lies in the ability to ensure the semantic reliability of the extracted knowledge and to control error propagation during the continuous update of the memory.
Indeed, a maintenance memory is not static: equipment, procedures, and diagnostics evolve over time.
This constraint involves explicitly accounting for temporality, recording successive states, versioning knowledge, and tracking repeated interventions, as well as ensuring the incremental update of the model without losing consistency. 
This involves integrating temporal reasoning logic (historization, validity, obsolescence) within the system’s search and recommendation mechanisms, data invalidation processes, and abstraction mechanisms deriving generic and reusable knowledge from specific maintenance instances.

\paragraph{H3.} A hybrid extraction pipeline, combining an LLM for entity and relationship detection, linguistic rules for causal and sequential structures, and ontological alignment for typing, could produce more semantically reliable triples than a purely neural extraction approach. An architecture that combines hybrid extraction with an explicit temporal layer will maintain a stable level of consistency over multiple update cycles, whereas an architecture lacking either of these two components will see its errors propagate.

\section{Preliminary Results}\label{PResults}

To address our first research question (RQ1), we conducted a comparative study of memory across three fields:  cognitive science, knowledge management, and artificial intelligence.
As aforementioned, human memory often serves as the inspiration for recent agentic memory systems~\cite{DBLP:journals/corr/abs-2504-15965}. In organizational memory, someone decides what is stored, who can access it, and what can be modified, and how, which makes it one of the closest precedents for the memory systems now being built for AI agents.
When it comes to human memory, we drew on the work of leading figures in the field, such as Baddeley, Tulving, and Squire. We did the same for organizational memory, drawing on the work of figures such as Stein, Walsh, and Ungson. For agentic memory, as we are currently witnessing an explosion of new memory frameworks in the literature, we began with analysing recent surveys~\cite{DBLP:journals/corr/abs-2512-13564,DBLP:journals/corr/abs-2504-15965,DBLP:journals/tois/ZhangDBMLCZDW25}. We also conducted a literature review using SciLex~\cite{scilex2026}, allowing us to retrieve 400 publications from 2023 to 2026 indexed in Springer, OpenAlex, arXiv, DBLP, IEEE, HAL, and Semantic Scholar.

\begin{figure}[!htbp]
  \centering
  \includegraphics[width=1.0\textwidth]{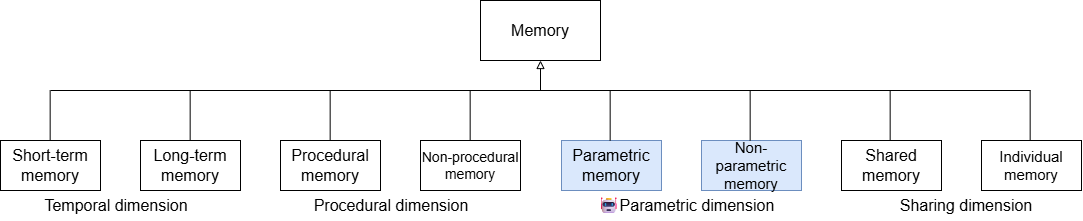} 
  \caption{Four memory dimensions of memory. The parametric dimension is specific to agentic memory.
  }
  \label{Dimensions}
\end{figure}

Our study of human memory, organizational memory, and memory for AI agents led us to the development of a taxonomy whose purpose remains confined to agentic memory: the other two fields are drawn upon for the distinctions they offer rather than described for their own sake.
We decided to consider memory as a mechanism defined by its main processes, which are Acquisition, Retention, Maintenance and Retrieval, and for which we established definitions. Therefore, memory is defined by its capacity to acquire, store, retain, manage, and retrieve information.
We also established definitions of memory categories, and assigned them to the four dimensions we consider: temporal, procedural, parametric (specific to the domain of AI/agentic memory), and sharing  (Fig.~\ref{Dimensions}).

\begin{figure}[!htbp]
  \centering
  \includegraphics[width=0.77\textwidth]{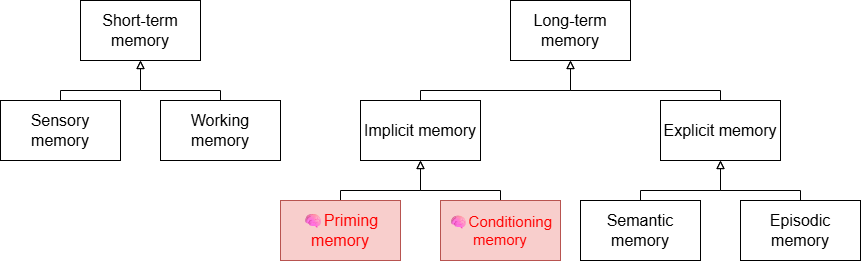} 
  \caption{Hierarchy of memory subcategories for the temporal dimension. Priming memory and conditioning memory are specific to human cognition.}
  \label{Hierarchy}
\end{figure}

The primary dimension is the temporal dimension, as it has been the focus of the most research. It contains a hierarchy of subcategories of memory (Fig.~\ref{Hierarchy}). This kind of hierarchy was already established, e.g., in the field of cognitive science~\cite{squire2004memory}, but to reconcile and integrate the definitions of the different fields, we had to take positions on some categories. For instance, procedural memory has been considered in our work as an orthogonal dimension. 

\subsection{Alignment with our Use Case Scenario}

Our taxonomy enables the specification of memory forms required for our use case scenario. Intervention reports, which document the actions performed on a given piece of equipment at a given time, are handled by an episodic memory: they are dated, location-specific, and unique. Technical documentation is handled by a semantic memory: it describes the properties of the equipment and the relationships between its components, independently of any specific event. The procedural memory, on the other hand, operates on both intervention reports and technical documentations by reconstructing the ordered sequences of actions that lead from a symptom to a resolution, whether these sequences are prescribed by the documentation or evidenced by repeated interventions. Finally, retention of information throughout the interaction with the technician (e.g., the equipment in question, the hypotheses already ruled out, and the constraints identified along the way) constitutes a working memory, where the data is transient and erased once the intervention is complete. Each of these types of memory is fed by a different source, requires a distinct construction process, and is subject to different update and invalidation mechanisms. A single, undifferentiated memory storage space would either impose the constraints of the most demanding type on all of them or lose the distinctions upon which retrieval and attribution depend.

\subsection{SKOS Formalization}

In order for our taxonomy to be used as a reference framework and support analysis and design in scientific communication, (semi-automated) literature review, and interoperability, it has to be shareable, referenceable, machine-readable, and extensible.
We therefore formalized it as a SKOS thesaurus: DORY (Duty Of Remembering memorY) published under the namespace \url{http://ns.inria.fr/dory/voc/} with content negotiation. Each memory concept has a persistent URI derived from this base (e.g.
\url{http://ns.inria.fr/dory/voc/WorkingMemory}), so that any resource can be cited and linked from external datasets and tools.
Every entry of our taxonomy is modeled as a \texttt{skos:Concept} and belongs to the \texttt{skos:ConceptScheme} \texttt{dory:MemoryTaxonomy} gathering all the concepts of memory and whose unique top concept represents the unified notion of \textit{Memory} defined in the previous section. The consolidated definitions produced in this work are attached directly to their concepts through the property \texttt{skos:definition}. 
Fig.~\ref{fig:short-term} shows an example description of a concept in DORY. 

As explained, the central challenge motivating our work is that cognitive sciences, knowledge management, and agentic AI use partially overlapping terminologies while assigning different meanings and scopes to the same terms. Rather than addressing this issue by creating a separate concept for each discipline-specific usage of a term, DORY adopts an evidence-based stance: each type of memory is represented by a single unified concept, while the way in which each discipline defines it is captured by linking the scientific literature to the labels associated to that concept through quotes. 
Technically, formalization relies on the SKOS-XL extension in which labels are reified as \texttt{skosxl:Label} resources (e.g. l.~9 on Fig.~\ref{fig:short-term}). Each label is then supported by one or more \texttt{bibo:Quote} resources (e.g. l.~16 on Fig.~\ref{fig:short-term}) connected via the property  \texttt{dct:source}, that preserve the exact wording of the definition found in the source together with its bibliographic reference. Each quote is also related to the core memory concept of the discipline from which it originates through the property \texttt{dct:subject} (l.~17 on Fig.~\ref{fig:short-term}). 
Given a DORY concept, this modeling choice makes it possible to observe how cognitive science, knowledge management, and agentic AI work each phrase the concept, and where their terminologies converge or diverge, based on traceable evidence from the literature. 
As a result, DORY contains a total of 19 concepts, 25 labels, drawn from 19 articles from which we extracted 67 quotes. 

\begin{figure}[h]
\begin{lstlisting}[language=Turtle, xleftmargin=1.8em]
dory:ShortTermMemory a skos:Concept ;
    skos:broader dory:Memory ;
    skosxl:prefLabel dory:ShortTermMemoryLabel;
    skosxl:altLabel dory:ShortTermMemoryAltLabel ;
    skos:definition "A memory where information is maintained for a limited period of time, often for the duration of a specific task."@en ;
    skos:narrower dory:WorkingMemory;
    skos:narrower dory:SensoryMemory .

dory:ShortTermMemoryLabel a skosxl:Label ;
    skosxl:literalForm "Short-Term Memory"@en, "Mémoire à court terme"@fr ;
    dct:source dory:WuQuote2 ;
    dct:source dory:HuQuote3;
    dct:source dory:HuQuote4;
    dct:source dory:SteinQuote2.

dory:WuQuote2 a bibo:Quote ;
    dct:subject dory:HumanMemory ;
    dct:isPartOf <https://doi.org/10.48550/arXiv.2504.15965> ;
    rdf:value "Short-term memory refers to the information we temporarily store and process, typically lasting from a few seconds to a few minutes, and includes sensory memory and working memory" .
\end{lstlisting}
    \caption{Excerpt of the formalization of the short-term memory concept in DORY.}
    \label{fig:short-term}
\end{figure}

\section{Evaluation}\label{Evaluation}

As already stated in Section~\ref{BD}, existing memory frameworks are usually evaluated on generic conversation-oriented benchmarks, such as LoCoMo~\cite{DBLP:conf/acl/MaharanaLTBBF24} or LongMemEval~\cite{DBLP:conf/iclr/WuWYZCY25}, that are not relevant to the use case of industrial maintenance. Some existing datasets related to industrial maintenance may prove useful. However, given the specific nature of the use cases in this domain, it may be necessary to extend them or build our own benchmark. In this case, a possible approach lies in the generation of synthetic data. Indeed, several studies present the generation and use of synthetic data as a solution to the need for large amounts of data in LLMs, thereby eliminating the need for the time-consuming task of manual annotation~\cite{DBLP:conf/sigdial/VlachosSFMPSA25,DBLP:conf/acl/0002YLWN25,DBLP:conf/coling/SchmidtBV24}.

Furthermore, evaluating a structured memory goes beyond traditional metrics of precision or recall. 
For instance, token consumption should not be overlooked as high token consumption incurs costs that may be undesirable in an industrial setting. 
Hence, the challenge lies in designing evaluation criteria that combine semantic, procedural, and operational
dimensions: KG internal consistency, recommendation relevance, impact on maintenance request 
processing time, and explainability. The goal is to develop a two-level
evaluation methodology, intrinsic (graph quality) and extrinsic (performance of the augmented CMMS), to demonstrate the value of the memory in an industrial context.

\section{Conclusion}
\label{Conclusion}

This thesis addresses the problem of the loss of know-how in industrial maintenance environments by structuring technicians’ collective memory within a KG. Given that current practices still rely heavily on an informal and fragile transmission of expertise, three research questions were formulated, covering the assessments of needed memory forms, the actual design of the memory system, its population and update from heterogeneous sources, and its evaluation in an operational context.
Preliminary work has resulted in an unified taxonomy of memory categories drawing from the fields of human cognition, organizational knowledge management, and artificial intelligence. This outcome provides the conceptual foundation necessary for designing the envisioned memory system.

Next steps involve further assessing the memory forms needed for our scenario with the support of our taxonomy and designing the KG model itself based on ontologies from the industrial sector. 
Then, we will develop pipelines to extract data from intervention reports and technical documentation, to populate or update the relevant memories. Finally, the system will be evaluated considering the KG’s quality (consistency, completeness, freshness) and the CMMS performance (reduction in diagnostic time, relevance of recommendations, explainability).

\begin{credits}
\subsubsection{\ackname} This work was supported by the French government through the France 2030 investment plan managed by the National Research Agency (ANR), as part of the Initiative of Excellence Université Côte d’Azur (\href{https://anr.fr/ProjetIA-15-IDEX-0001}{ANR-15-IDEX-0001}), and by the 3IA Côte d’Azur (ANR-23-IACL-0001).

\subsubsection{\discintname}
The author has no competing interests to declare that are
relevant to the content of this article.
\end{credits}

\bibliographystyle{splncs04}
\bibliography{refs}
\end{document}